\documentclass[conference]{IEEEtran}
\usepackage{times}

\usepackage{multicol}
\usepackage[bookmarks=true]{hyperref}
\usepackage{xcolor}
\usepackage{booktabs}
\usepackage{multirow}
\usepackage{amssymb}
\usepackage{graphicx}
\usepackage{amsmath}
\usepackage{amssymb}
\usepackage{bbm}
\usepackage{cite}

\begin{document}

% paper title
\title{Learning Spatial Representations with Distance Fields for Diffusion-Based Local Navigation}

% You will get a Paper-ID when submitting a pdf file to the conference system
% \author{Paper-ID 943}

\author{Eunjin Son \qquad Sang Jun Lee*\\
\authorblockA{Jeonbuk National University, Republic of Korea \\
\{eunjinson, sj.lee\}@jbnu.ac.kr}
}

% avoiding spaces at the end of the author lines is not a problem with
% conference papers because we don't use \thanks or \IEEEmembership

% for over three affiliations, or if they all won't fit within the width
% of the page, use this alternative format:
% 
%\author{\authorblockN{Michael Shell\authorrefmark{1},
%Homer Simpson\authorrefmark{2},
%James Kirk\authorrefmark{3}, 
%Montgomery Scott\authorrefmark{3} and
%Eldon Tyrell\authorrefmark{4}}
%\authorblockA{\authorrefmark{1}School of Electrical and Computer Engineering\\
%Georgia Institute of Technology,
%Atlanta, Georgia 30332--0250\\ Email: mshell@ece.gatech.edu}
%\authorblockA{\authorrefmark{2}Twentieth Century Fox, Springfield, USA\\
%Email: homer@thesimpsons.com}
%\authorblockA{\authorrefmark{3}Starfleet Academy, San Francisco, California 96678-2391\\
%Telephone: (800) 555--1212, Fax: (888) 555--1212}
%\authorblockA{\authorrefmark{4}Tyrell Inc., 123 Replicant Street, Los Angeles, California 90210--4321}}

\maketitle

\begin{abstract}
% Visual local planning aims to enable robots to navigate toward target goals based on visual observations.
Visual local planning aims to navigate robots toward target destinations using visual observations.
% Recent diffusion-based methods have emerged as a promising solution for capturing multiple feasible trajectories toward the same goal.
Recent diffusion-based methods have shown promise in modeling multiple trajectories toward the same goal.
% However, existing methods primarily rely on camera-view features for trajectory generation and critic-based selection for identifying feasible candidates.
% However, existing methods mainly rely on camera-view features to generate candidates and critics to select the best one for execution.
However, existing methods mainly rely on camera-view features with limited spatial context for trajectory generation and critics for selecting the best candidate.
% These approaches lack explicit spatial representations of obstacle clearance, while their safety remains constrained by the quality of generated trajectories.
% Without explicit spatial modeling of obstacle clearance during trajectory generation, even critic-based selection may fail to ensure safe navigation.
% Without explicit spatial modeling of obstacle clearance during trajectory generation, the selected trajectories may remain unsafe despite critic-based evaluation.
% The effectiveness of such critic-based selection is inherently limited by the quality of the generated trajectories.
% Limited spatial awareness can hinder obstacle-aware trajectory generation, thereby limiting the effectiveness of critic-based selection, which inherently depends on the quality of the generated candidates.
Limited spatial awareness can compromise obstacle-aware trajectory generation.
This poses a challenge for critic-based selection, whose effectiveness depends on the quality of the generated candidates.
In this paper, we propose DifiNav, a diffusion-based navigation framework that incorporates distance-field information into both spatial conditioning and trajectory learning.
Specifically, we construct a robot-centric bird's-eye-view representation from sequential depth observations and enhance it with distance-field cues.
Furthermore, we introduce a differentiable collision-energy regularization objective that penalizes insufficient obstacle clearance, encouraging safer trajectory generation during training.
% We evaluate DifiNav on the InternVLA-N1 System-1 benchmark, \textcolor{red}{achieving success rates of 90.1\% and 71.8\% on ClutteredEnv and InternScenes, respectively.}
We evaluate DifiNav on the InternVLA-N1 System-1 benchmark, achieving superior performance in terms of navigation success and path efficiency on both ClutteredEnv and InternScenes.
% Experimental results show that our method generates safer trajectories with improved obstacle clearance compared with existing diffusion-based planners.
Experimental results demonstrate that our method enables safer and more reliable navigation with improved obstacle clearance.

\end{abstract}

\IEEEpeerreviewmaketitle

\section{Introduction}

Visual navigation aims to enable robots to reach target destinations while avoiding obstacles based on visual observations.
It is a fundamental capability for autonomous robotic systems and is particularly important in complex environments.
Recent learning-based approaches~\cite{shah2023gnm,Yang-RSS-23,roth2024viplanner,wijmans2019dd,shah2023vint} have focused on local planning, directly generating feasible trajectories from sensory observations and relative goal positions.
A key characteristic of local planning is that the solution is not necessarily unique, as multiple feasible trajectories may exist toward the same goal, reflecting diverse navigation behaviors and alternative routes around obstacles.
% To capture this inherent multimodality, diffusion-based approaches~\cite{janner2022diffuser, chi2023diffusionpolicy,Ze2024DP3,wang2024sparse} have emerged as a promising framework for modeling diverse behaviors in robot planning and control.
With their ability to capture this multimodality, diffusion models~\cite{janner2022diffuser, chi2023diffusionpolicy,Ze2024DP3,wang2024sparse} have emerged as a promising approach to robot planning and control.

% Diffusion-based navigation policies~\cite{sridhar2024nomad,wang2026sand,cai2026navdp} commonly condition trajectory generation on current or sequential visual observations.
Diffusion-based navigation policies~\cite{sridhar2024nomad,wang2026sand,cai2026navdp} commonly condition trajectory generation on forward-facing visual observations.
While depth observations provide geometric cues, their features are organized in the camera view rather than in a robot-centric spatial representation.
To address this limitation, recent works have explored spatially structured geometric modeling for navigation, including 3D reconstruction~\cite{peng2026logoplanner} and bird's-eye-view (BEV) occupancy prediction~\cite{liu2026echonav}.
% By capturing geometric information beyond the camera perspective, these approaches provide spatial context for navigation and planning.
% These approaches provide spatial context beyond individual camera observations by capturing the geometric structure of the surrounding environment.
These approaches provide richer spatial context by capturing the geometric structure of the surrounding environment.
In particular, BEV representations offer a robot-centric top-down view, facilitating more intuitive reasoning about obstacle locations and traversable regions for local planning.

% Building on multimodal trajectory generation, recent diffusion-based methods have further incorporated trajectory evaluation mechanisms to select the optimal path from generated candidates.
Building on multimodal trajectory generation, recent diffusion-based methods employ trajectory evaluation to select the optimal path from multiple candidates.
Specifically, NavDP~\cite{cai2026navdp} introduces a critic trained with privileged geometric information, while SanD-Planner~\cite{wang2026sand} generates B-spline trajectories and evaluates them using a Euclidean Signed Distance Field (ESDF)-based critic.
Although these evaluation strategies consider trajectory safety and goal proximity, their effectiveness remains constrained by the quality of the generated candidates.
If none of the generated trajectories maintain sufficient obstacle clearance, even critic-based selection cannot ensure safe navigation.
% This limitation motivates incorporating geometric safety constraints directly into trajectory generation rather than relying solely on post-hoc evaluation.
This limitation motivates the direct integration of geometric safety constraints into trajectory generation rather than relying solely on post-hoc evaluation.

In this paper, we propose DifiNav, a diffusion-based local planning framework that leverages distance-field information for spatial representation learning and trajectory generation.
% Rather than relying solely on post-hoc candidate selection, our approach aims to improve planning safety through spatial conditioning and diffusion policy training.
% Our approach aims to improve spatial awareness of the surrounding environment and reduce collision risks in generated trajectories.
% We hypothesize that incorporating obstacle clearance information into both spatial conditioning and trajectory learning improves the safety of generated trajectories, thereby enabling reliable navigation beyond critic-based selection alone.
Our work stems from the idea that incorporating obstacle clearance into both spatial conditioning and trajectory learning can improve the safety of generated trajectories, thereby enabling reliable navigation.
To this end, we construct a robot-centric BEV representation from historical depth observations, extending spatial awareness beyond the current field of view.
The representation is enhanced with distance-field cues to encode obstacle geometry and clearance.
In addition, we introduce a differentiable collision-energy regularization objective that penalizes insufficient clearance along predicted trajectories, encouraging the diffusion policy to learn safer navigation behaviors.
% We evaluate DifiNav on the InternVLA-N1 System-1 benchmark~\cite{cai2026navdp}, which includes ClutteredEnv and InternScenes, through online simulations.
% Experimental results show that DifiNav achieves the highest navigation performance, \textcolor{red}{with success rates of 90.1\% and 71.8\% on ClutteredEnv and InternScenes, respectively}, while exhibiting more stable planning in challenging scenarios.
We evaluate DifiNav through online simulations on ClutteredEnv and InternScenes from the InternVLA-N1 System-1 benchmark~\cite{cai2026navdp}.
Experimental results show that DifiNav achieves the best navigation performance, with success rates of 89.0\% and 76.4\% on ClutteredEnv-Hard and InternScenes-Commercial, respectively, while exhibiting more stable planning in challenging scenarios.
To summarize, our main contributions are as follows:
\begin{itemize}
\item{We propose DifiNav, a diffusion-based local navigation framework that builds a robot-centric BEV representation from historical depth observations and incorporates distance-field cues to encode obstacle clearance.}
\item{We introduce a differentiable collision-energy regularization that penalizes collision risks along generated trajectories to encourage safer planning during training.}
% \item{Experimental results show that DifiNav achieves the best navigation performance across diverse environments, demonstrating improved navigation safety.}
\item{DifiNav achieves the best navigation performance across diverse environments, with reliable obstacle avoidance around corners and through narrow passages.}
\end{itemize}

\section{Related works}
\label{sec:rw}

%-------------------------------------------------------------------------
\subsection{Visual navigation}

% Traditional visual navigation~\cite{yasuda2020autonomous,cadena2016past,siegwart2011introduction} relies on modular pipelines that integrate perception, localization, mapping, and planning.
% While modular approaches enable explicit geometric reasoning, their performance can be affected by error propagation across modules and the limitations of handcrafted planning rules.
% Learning-based approaches address these limitations by learning navigation policies from sensory observations, primarily through reinforcement learning (RL) and imitation learning (IL).
% RL~\cite{wijmans2019dd,faust2018prm,shi2019end,liu2020robot,hoeller2021learning} learns navigation behaviors through environmental interaction but often requires extensive training experience, whereas IL~\cite{bojarski2016end,shah2023vint,shah2021ving,pfeiffer2017perception,ehsani2024spoc} learns from expert demonstrations, reducing training complexity while requiring substantial effort to collect expert data.
% Recent works~\cite{Yang-RSS-23,roth2024viplanner,sridhar2024nomad,wang2026sand,cai2026navdp} have further advanced learning-based navigation toward end-to-end local trajectory planning, directly predicting trajectories from visual observations.
% Building upon these advances, diffusion-based policies have gained attention for their ability to model multimodal trajectory distributions.
Recent learning-based visual navigation works have advanced toward end-to-end local trajectory planning~\cite{Yang-RSS-23,roth2024viplanner,sridhar2024nomad,wang2026sand,cai2026navdp}.
In particular, diffusion-based policies have gained attention for their ability to model multimodal trajectory distributions~\cite{janner2022diffuser, chi2023diffusionpolicy,Ze2024DP3,wang2024sparse,sridhar2024nomad,cai2026navdp,wang2026sand}.
% The diffusion model~\cite{ho2020denoising} learns complex data distributions through iterative denoising processes.
% Diffusion Policy~\cite{chi2023diffusionpolicy} extends this generative framework to robotic control, enabling the modeling of multimodal action distributions conditioned on sensory observations.
% Recent navigation methods have adopted diffusion-based policies for goal-directed trajectory generation.
NoMaD~\cite{sridhar2024nomad} employs goal masking to unify goal-conditioned navigation and goal-agnostic exploration within a single diffusion policy, while NavDP~\cite{cai2026navdp} leverages privileged geometric information and contrastive negative samples to train a critic for trajectory selection.
More recently, SanD-Planner~\cite{wang2026sand} introduces a compact B-spline trajectory representation and employs an ESDF-based geometric critic for trajectory evaluation.
Nevertheless, critic-based trajectory selection remains constrained by the quality of the generated candidates, as it cannot directly improve trajectories with insufficient obstacle clearance.
% This motivates incorporating geometric safety objectives into the trajectory generation process to encourage safer candidate trajectories.
This motivates the introduction of geometric safety objectives to encourage safer trajectory generation.

%-------------------------------------------------------------------------
\subsection{BEV representation for navigation}
% BEV representations organize scene in a top-down view, enabling intuitive reasoning about spatial relationships.
BEV representations transform visual features into a top-down view to capture spatial relationships.
% Early vision-based approaches, such as Lift-Splat-Shoot~\cite{philion2020lift}, construct BEV features through depth-based feature lifting and projection from multi-camera images.
% Foundational approaches~\cite{philion2020lift,li2022bevformer} construct BEV features from multi-view observations using geometric projection or attention-based aggregation.
Established approaches~\cite{philion2020lift,li2022bevformer} construct BEV features from multi-view observations using calibration-based projection.
% BEVFormer~\cite{li2022bevformer} employs learnable BEV queries with geometry-guided spatial cross-attention and temporal self-attention to integrate multi-view and historical features.
To reduce dependence on explicit geometric modeling, ViGT~\cite{shirokov2026visual} learns an implicit image-to-BEV transformation through attention-based feature aggregation, enabling 3D occupancy prediction.
Recent navigation approaches~\cite{peng2026logoplanner,liu2026echonav,ramakrishnan2020occupancy,wang2021learning} have also explored spatial representations for local planning.
LoGoPlanner~\cite{peng2026logoplanner} reconstructs 3D scene geometry and estimates ego-state from image sequences to support diffusion-based trajectory planning.
EchoNav~\cite{liu2026echonav} addresses BEV occupancy completion by selectively fusing historical observations to predict occupied and free regions, with the resulting maps further evaluated through Dijkstra-based path planning.
Inspired by these advances, we construct a robot-centric BEV representation from historical depth observations and enhance it with distance-field information to encode obstacle geometry and clearance for local planning.

\begin{figure*}[t!]
\centering{\includegraphics[width=\linewidth]{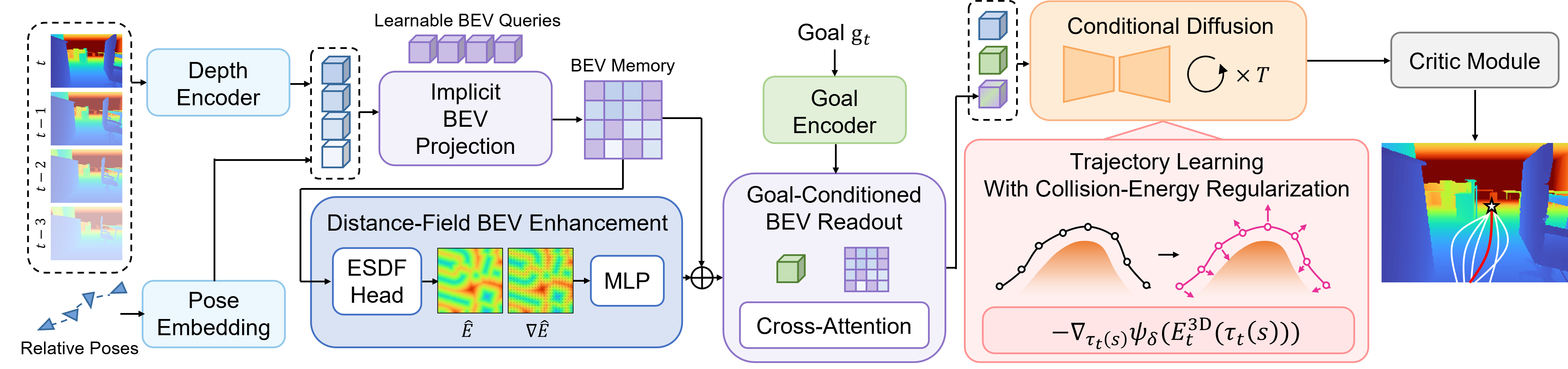}}
   \caption{Overview of DifiNav. Given sequential depth frames, relative poses, and a goal, the framework builds a BEV representation through implicit projection and enhances it with predicted distance-field cues. A goal-conditioned BEV readout extracts goal-relevant spatial features, which are combined with the current depth tokens and the goal token to condition the diffusion policy. The diffusion policy generates multiple B-spline trajectories, and a critic module selects the best trajectory. During training only, collision-energy regularization is introduced to encourage sufficient obstacle clearance along generated trajectories.}
    \label{fig:overview}
\end{figure*}

\subsection{Differentiable planning objectives}
Differentiable planning objectives enable trajectory optimization under collision avoidance and task constraints.
In conventional motion planning, GPMP2~\cite{mukadam2018continuous} employs smoothness priors and signed-distance-based obstacle costs for continuous-time motion planning.
Recent diffusion-based methods have also employed differentiable objectives, with Motion Planning Diffusion~\cite{carvalho2025motion} applying cost gradients during inference and PRESTO~\cite{seo2025presto} introducing collision penalties during training.
% Learning-based approaches, such as iPlanner~\cite{Yang-RSS-23} and ViPlanner~\cite{roth2024viplanner}, integrate geometric and semantic costs into trajectory learning.
In visual navigation, learning-based approaches leverage geometric costs for trajectory learning~\cite{Yang-RSS-23}, with further consideration of semantic traversability~\cite{roth2024viplanner}.
% Diffusion-based methods also employ differentiable objectives, with Motion Planning Diffusion~\cite{carvalho2025motion} applying cost gradients during inference and PRESTO~\cite{seo2025presto} introducing collision penalties during training.
Building on these advances, we introduce a noise-weighted collision-energy regularization to promote obstacle avoidance during training for visual local navigation.

\section{Methods}
Visual local navigation aims to generate a feasible trajectory toward target goals while avoiding surrounding obstacles.
% Our objective is to learn a navigation policy that predicts local trajectories from sequential depth observations.
% Specifically, at time $t$, the robot uses four depth images $\mathcal{O}_t=[I_{t-3},I_{t-2},I_{t-1},I_t]$ and a target goal $\mathbf{g}_t=[x_t,y_t,z_t]^\top$ expressed in the current robot frame.
At time $t$, the robot receives four consecutive depth images
$\mathcal{O}_t=[D_{t-3},D_{t-2},D_{t-1},D_t]$
and a target goal $\mathbf{g}_t=[x_t,y_t,z_t]^\top$ expressed in the current robot frame.
% To capture planning multimodality, we employ a diffusion policy $\pi_\theta$ that models the conditional trajectory distribution
To capture planning multimodality, we employ a diffusion policy $\pi_\theta$ as follows:
\begin{equation}
\tau_t \sim \pi_\theta(\tau\mid\mathcal{O}_t,\mathbf{g}_t),
\end{equation}
where $\tau_t$ denotes a local trajectory.
% Our key idea is to learn a spatial representation that captures obstacle clearance for diffusion-based local planning.
Our key idea is to learn a spatial representation of the surrounding environment and exploit geometric information to generate safer trajectories.
To this end, we build a BEV representation from historical observations and enhance it with distance-field cues to encode obstacle clearance.
% To this end, we enhance a BEV representation with predicted distance-field features and introduce collision-energy regularization to encourage safer planning.
We further introduce differentiable collision-energy regularization to improve the safety of generated trajectories during policy training.
An overview of our framework is shown in Fig.~\ref{fig:overview}.

%-------------------------------------------------------------------------
\subsection{Conditioning encoder}
Each depth image $D_i\in\mathcal{O}_t$ is encoded by a shared ResNet-18 into spatial tokens $F_i\in\mathbb{R}^{HW\times C}$, where $H$, $W$, and $C$ denote the height, width, and channel dimension, respectively.
To account for robot motion, we encode the relative pose of each observation using an MLP and add the resulting embedding to its depth tokens.
The normalized goal coordinates are separately encoded into a goal token through another MLP.
% These tokens are used for BEV construction and diffusion conditioning.
%-------------------------------------------------------------------------
\subsection{Distance-field-aware spatial representation}
\label{sec:bev}
% To better capture the spatial structure of the surrounding environment beyond the current camera view, we build a robot-centric BEV representation from historical observations.
To capture spatial context beyond the current camera view, we build a robot-centric BEV representation from historical depth observations.
Specifically, we use learnable BEV queries to aggregate pose-aware depth features through cross-attention into a spatially structured BEV memory $M_t$.
This approach enables BEV construction without explicit geometric projection.

\vspace{3pt}
\noindent\textbf{Distance-field BEV enhancement.}
% Since the BEV memory is formed through implicit projection, its geometric structure is not explicitly constrained.
% Since the BEV memory is implicitly projected, its features lack geometric constraints for alignment with the surrounding structure.
Since the BEV memory is constructed through implicit projection, its features are not directly constrained to align with the surrounding geometry.
% To model obstacle clearance, we predict a local ESDF $\hat{E}_t$ from the BEV memory using an ESDF head consisting of a $1\times1$ convolutional layer.
To model obstacle clearance, we predict a local ESDF $\hat{E}_t$ from the BEV memory using a $1\times1$ convolutional head.
% The predicted distance-field provides obstacle clearance at each location, while its spatial gradients indicate the direction of increasing clearance.
% We fuse these cues and spatial coordinates with the original BEV memory using an MLP
% \begin{equation}
% \tilde{M}_t(\mathbf{x})
% =
% M_t(\mathbf{x})
% +
% \phi_{\mathrm{geo}}
% \left(
% \left[
% \frac{x}{s_b},\frac{y}{s_b},
% \hat{D}_t(\mathbf{x}),
% \nabla\hat{D}_t(\mathbf{x})
% \right]
% \right),
% \end{equation}
% where $\hat{D}$ denotes the predicted distance field, $\mathbf{x}=[x,y]^\top$ is a BEV grid location, and $s_b$ is a coordinate normalization factor.
% The spatial gradients are computed using finite differences.
% To supervise the distance-field prediction, we obtain a local ground-truth ESDF $D_t^{\mathrm{GT}}$ from a precomputed global ESDF in the current robot frame.
% The geometry loss is defined over valid BEV grid cells as
% \begin{equation}
% \mathcal{L}_{\mathrm{geo}} =
% \mathbb{E}_{\mathbf{x}\in\Omega_t}
% \left[
% \operatorname{SmoothL1}
% \left(
% \hat{D}_t(\mathbf{x}),
% D_t^{\mathrm{GT}}(\mathbf{x})
% \right)
% \right],
% \end{equation}
% where $\Omega_t$ denotes the set of valid GT grid cells.
% For geometry supervision, a local 2D ESDF $E_t^{\mathrm{2D}}$ is extracted from a precomputed global 3D ESDF $E^{\mathrm{3D}}$ in the current robot frame.
For geometry supervision, we extract a local 2D ESDF $E_t^{\mathrm{2D}}$ in the current robot frame from a precomputed global 3D ESDF $E^{\mathrm{3D}}$.
% The geometry loss over valid BEV grid cells is defined as
The geometry loss is defined as
\begin{equation}
\mathcal{L}_{\mathrm{geo}} =
\mathbb{E}_{\mathbf{x}\in\Omega_t}
\left[
\operatorname{SmoothL1}
\left(
\hat{E}_t(\mathbf{x}),
E_t^{\mathrm{2D}}(\mathbf{x})
\right)
\right],
\end{equation}
% where $\Omega_t$ is the set of valid GT grid cells.
where $\mathbf{x}=[x,y]^\top$ denotes a BEV grid location in the robot frame, and $\Omega_t$ is the set of valid GT grid locations.

% The $\hat{D}_t$ indicate obstacle clearance, while their spatial gradients point toward increasing clearance.
% We enhance the BEV memory by incorporating these cues and spatial coordinates through an MLP $\phi_{\mathrm{geo}}$:
We then enhance $M_t$ with predicted ESDF, their spatial gradients, and BEV coordinates using an MLP $\phi_{\mathrm{geo}}$:
\begin{equation}
\tilde{M}_t =
M_t +
\phi_{\mathrm{geo}}
\left(
\left[
\hat{E}_t,
\nabla\hat{E}_t,
\frac{\mathbf{C}_b}{s_b}
\right]
\right),
\end{equation}
% where $s_b$ is a normalization factor, and spatial gradients are computed via finite differences.
where $\mathbf{C}_b$ denotes the BEV coordinate map,
$s_b$ is a scaling factor,
and the spatial gradients are computed via finite differences.

\vspace{3pt}
\noindent\textbf{Goal-conditioned BEV readout.}
% To focus on goal-relevant regions of the BEV memory, we employ a goal-conditioned BEV readout.
% Since the enhanced BEV memory contains spatial features across the entire local area, directly using all BEV features as diffusion conditioning would increase computational cost.
% Instead, we use a set of 16 learnable readout queries $Q^{\mathrm{read}}\in\mathbb{R}^{16\times 
% C}$ to extract spatial information relevant to the navigation goal.
% Specifically, the goal embedding $e_t^g$ is added to each readout query, which attends to the enhanced BEV memory $\tilde{M}_t$ through cross-attention.
% This allows the queries to selectively aggregate spatial features relevant to the target goal.
% The resulting readout tokens are then concatenated with the current depth tokens and goal tokens to form the diffusion condition $c_t$.
% Through these goal-relevant BEV features, the diffusion policy can leverage both immediate visual information and geometry-aware spatial context for trajectory generation.
To efficiently extract goal-relevant spatial information, we employ a goal-conditioned BEV readout instead of using the entire BEV memory for diffusion conditioning.
Specifically, we use 16 learnable readout queries $Q^{\mathrm{read}}\in\mathbb{R}^{16\times C}$, each augmented with the goal token.
These queries attend to the enhanced BEV memory $\tilde{M}_t$ through cross-attention to extract goal-relevant spatial features.
The resulting readout tokens are concatenated with the current depth tokens and the goal token to form the diffusion condition $c_t$.
This enables the diffusion policy to leverage both immediate visual observations and historically aggregated spatial context for trajectory generation.
%-------------------------------------------------------------------------
\subsection{Diffusion policy}
We use a conditional diffusion policy $\pi_\theta(\tau\mid c_t)$ to model the trajectory distribution conditioned on $c_t$.
% Following SanD-Planner~\cite{wang2026sand}, the predicted trajectory $\tau_t$ is parameterized by $N$ control points of a B-spline of degree $p$.
% Following SanD-Planner~\cite{wang2026sand}, we represent trajectories using $N$ B-spline control points.
% Let $X_0\in\mathbb{R}^{N\times3}$ denote the normalized expert control points in the current robot frame, where the first control point is fixed at the robot origin.
Following SanD-Planner~\cite{wang2026sand}, we parameterize trajectories as B-splines with $N$ control points.
Let $X_0\in\mathbb{R}^{N\times3}$ denote the normalized control points of an expert trajectory in the current robot frame, with the first control point fixed at the robot origin.
During training, a diffusion step $n$ and Gaussian noise $\epsilon\sim\mathcal{N}(0,I)$ are sampled to perturb the expert control points:
\begin{equation}
X_n = \sqrt{\bar{\alpha}_n}X_0 + \sqrt{1-\bar{\alpha}_n}\epsilon,
\end{equation}
where $\bar{\alpha}_n$ is the cumulative noise-schedule coefficient.
A conditional 1D U-Net is trained to predict the velocity target
\begin{equation}
v_n = \sqrt{\bar{\alpha}_n}\epsilon - \sqrt{1-\bar{\alpha}_n}X_0.
\end{equation}
The diffusion objective is defined as
\begin{equation}
\mathcal{L}_{\mathrm{diff}} =
\mathbb{E}_{X_0,n,\epsilon}
\left[
\left\|v_\theta(X_n,n,c_t)-v_n\right\|_2^2
\right].
\end{equation}
% The first control point ($j=0$) is excluded from the loss and remains fixed at the origin throughout noising and denoising.
The first control point is excluded from the loss and remains fixed at the origin throughout noising and denoising.

\begin{figure*}[t]
\centering{\includegraphics[width=\linewidth]{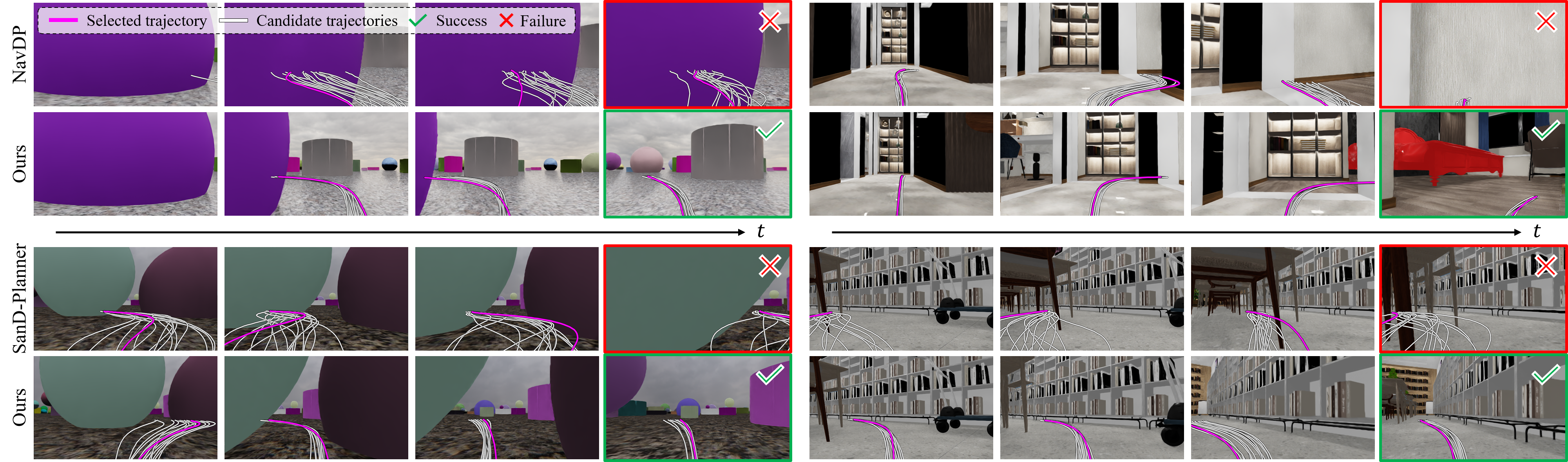}}
   \caption{Qualitative comparison between existing diffusion-based planners and DifiNav on ClutteredEnv and InternScenes.}
    \label{fig:qual}
\end{figure*}

%-------------------------------------------------------------------------
\subsection{Differentiable collision-energy regularization}
\label{sec:coll}
While the diffusion objective learns the distribution of expert trajectories, it does not directly account for collisions in generated trajectories.
To encourage safer trajectory generation, we introduce a differentiable collision-energy regularization that penalizes insufficient obstacle clearance along generated trajectories using the distance field.
For collision evaluation, we extract a local 3D ESDF $E_t^{\mathrm{3D}}$ from the global ESDF $E^{\mathrm{3D}}$.
% % For a trajectory $\tau_t$ parameterized by arc length $s$, let $\tau_t(s)\in\mathbb{R}^3$ denote the position along the trajectory.
% We then parameterize the trajectory $\tau_t$ by arc length $s$, where $\tau_t(s)\in\mathbb{R}^3$ denotes the corresponding position along the trajectory.
% We then resample the trajectory $\tau_t$ at uniform arc-length intervals, where $\tau_t(s)\in\mathbb{R}^3$ denotes the trajectory position at arc length $s$.
We then resample the trajectory $\tau_t$ at uniform arc-length intervals, where $\tau_t(s)\in\mathbb{R}^3$ denotes a point along the trajectory at arc length $s$.
Given the signed distance $d=E_t^{\mathrm{3D}}(\tau_t(s))$, the collision penalty is defined as $\psi_\delta(d)=[\delta-d]_+^2$, where $\delta$ denotes an additional safety margin and $[a]_+=\max(a,0)$.
The collision energy along the trajectory is formulated as
\begin{equation}
\mathcal{E}_{\mathrm{col}}(\tau_t;E_t^{\mathrm{3D}})
=
\frac{1}{L_{\tau_t}}
\int_0^{L_{\tau_t}}
\psi_\delta(E_t^{\mathrm{3D}}(\tau_t(s)))ds,
\end{equation}
where $L_{\tau_t}=\min(L_{\max},\operatorname{Length}(\tau_t))$ specifies the evaluated local segment.
% In practice, we approximate the integral using $M$ sampled trajectory points.

For each sampled trajectory point, the negative spatial gradient of the collision penalty is given by
\begin{equation}
\begin{aligned}
&-\nabla_{\tau_t(s)}
\psi_\delta(E_t^{\mathrm{3D}}(\tau_t(s)))\\
&\quad =
2[\delta-E_t^{\mathrm{3D}}(\tau_t(s))]_+
\nabla_{\tau_t(s)}E_t^{\mathrm{3D}}(\tau_t(s)).
\end{aligned}
\end{equation}
% This negative gradient encourages trajectory points to move toward regions with greater obstacle clearance.
% % Since the sampled trajectory points are differentiable with respect to the B-spline control points, collision-energy gradients can propagate to the diffusion network to encourage safer trajectory generation.
% Since the sampled trajectory is differentiable with respect to the B-spline control points, collision-energy gradients can propagate to the diffusion network to improve obstacle avoidance during trajectory generation.
This negative gradient encourages trajectory points to move toward regions of greater clearance.
Since the trajectory is differentiable with respect to the B-spline control points, collision-energy gradients can propagate to the diffusion network to improve its obstacle avoidance capability.

During training, we recover the clean control points from the predicted velocity $v_\theta(X_n,n,c_t)$ as follows:
\begin{equation}
\hat X_0=
\sqrt{\bar\alpha_n}X_n-
\sqrt{1-\bar\alpha_n}\,v_\theta(X_n,n,c_t).
\end{equation}
The denoised control points are inverse-normalized and used to obtain a B-spline trajectory $\tau_t$ for collision-energy regularization.
To reduce the influence of unreliable trajectory estimates at higher noise levels, we apply a timestep-dependent weight $w(n)=\bar\alpha_n$.
The overall training objective is
\begin{equation}
\mathcal L =
\mathcal L_{\mathrm{diff}}
+\lambda_g\mathcal L_{\mathrm{geo}}
+\lambda_c\mathbb E_{X_0,n,\epsilon}
\left[w(n)\mathcal{E}_{\mathrm{col}}(\tau_t;E_t^{\mathrm{3D}})\right],
\end{equation}
where $\lambda_g$ and $\lambda_c$ are the weights for the geometry and collision losses, respectively.

\subsection{Online inference}
During inference, DPM-Solver++~\cite{lu2025dpm} generates $K$ candidate trajectories $\tau_t^{(k)}$ conditioned on $c_t$, where $k=1,\ldots,K$.
After inverse normalization, each candidate is represented by control points $Q_t^{(k)}\in\mathbb{R}^{N\times3}$, defining a B-spline trajectory as
\begin{equation}
\tau_t^{(k)}(u) =
\sum_{j=0}^{N-1} B_{j,p}(u)Q_{t,j}^{(k)},
\quad u\in[0,1],
\end{equation}
where $Q_{t,j}^{(k)}$ denotes the $j$-th control point of candidate $k$, and $B_{j,p}$ is the corresponding B-spline basis function of degree $p$, defined by a clamped uniform knot vector.
% Each trajectory is resampled at uniform arc-length intervals over a local planning horizon.
Each trajectory is uniformly resampled along its arc length over a local planning horizon.
% As in prior work~\cite{wang2026sand}, we evaluate candidates using a critic that combines obstacle clearance and goal proximity.
% An ESDF $E_t$ is constructed from the current depth and used to evaluate the candidate trajectories.
% Following prior work~\cite{wang2026sand}, we use a critic to evaluate candidates based on obstacle clearance from the ESDF $D_t^{GT}$ and goal proximity.
% Following prior work~\cite{wang2026sand}, we use a critic to evaluate candidates based on obstacle clearance derived from the ESDF $D_t^{\mathrm{GT}}$ and goal proximity.
% Following prior work~\cite{wang2026sand}, we evaluate candidates using a critic that accounts for goal proximity and obstacle clearance
% obtained from a 3D ESDF computed from the current
% depth observation.
% The total critic cost is defined as
We adopt the same critic as SanD-Planner~\cite{wang2026sand} to evaluate candidates using an obstacle clearance cost $C_{\mathrm{clear}}$ and a goal proximity cost $C_{\mathrm{goal}}$.
The clearance cost is computed using a 3D ESDF obtained from the current depth observation.
The total critic cost is formulated as
\begin{equation}
C(\tau_t^{(k)}) =
\lambda_{\mathrm{clear}}
C_{\mathrm{clear}}(\tau_t^{(k)})
+\lambda_{\mathrm{goal}}
C_{\mathrm{goal}}(\tau_t^{(k)}).
\end{equation}
% where $C_{\mathrm{clear}}$ and $C_{\mathrm{goal}}$ denote the obstacle clearance and goal proximity costs, respectively, and $\lambda_{\mathrm{clear}},\lambda_{\mathrm{goal}}>0$ are their corresponding weights.
% where $C_{\mathrm{clear}}$ and $C_{\mathrm{goal}}$ denote the obstacle clearance and goal proximity costs, respectively.
% Finally, the optimal trajectory is selected based on the lowest critic cost, and planning is repeated as new observations become available.
The candidate with the lowest critic cost is selected, and planning is repeated as new observations become available.

%-------------------------------------------------------------------------

\section{Experiments}

%-------------------------------------------------------------------------
% \subsection{Simulation-based training dataset collection}
% We construct a training dataset using a geometry-based data collection pipeline adapted from NavDP.
% All training data are collected in Isaac Sim using its official environment assets, covering a variety of indoor environments.
% To ensure sufficient obstacle avoidance cases, we augment the scenes with additional objects while preserving feasible navigable paths.
% Start and goal positions are sampled from voxelized scene geometry, and initial paths are planned using A* algorithm, refined to improve obstacle clearance, and interpolated using cubic splines to obtain smooth navigation trajectories.
% After geometric validation, we render synchronized RGB-D observations under diverse camera configurations.
% Only episodes that pass both trajectory and observation quality checks are retained, resulting in a total of 454 training episodes.
% The number of episodes and the mean trajectory length for each scene are summarized in Table~\ref{}.
% Additional details are provided in the supplementary material.

%-------------------------------------------------------------------------

\subsection{Implementation details}
All experiments are conducted on a single NVIDIA RTX 6000 Ada Generation GPU.
% Training data are collected in Isaac Sim using a geometry-based pipeline adapted from NavDP, yielding 454 episodes with A*-planned and spline-interpolated expert trajectories.
Training data are collected in Isaac Sim, yielding 454 episodes with expert trajectories generated through A* planning and spline interpolation.
% The input consists of four consecutive depth images, replicating the first frame when history is insufficient.
We use four consecutive depth images, repeating the first if history is insufficient.
We define an $8\times8$ m BEV region with $x\in[-1,7]$ m and $y\in[-4,4]$ m on a $64\times64$ grid, using a spatial scaling factor of $s_b=4$.
Following SanD-Planner~\cite{wang2026sand}, trajectories are represented as cubic B-splines with $N=8$ control points and degree $p=3$.
We set $\lambda_g=1.0$ and $\lambda_c=5.0$, and evaluate collision energy over the first $L_{\max}=3$ m with $\delta=0.1$ m.
During inference, $K=16$ candidates are generated using DPM-Solver++ with 10 denoising steps, reduced to 5 with warm-start initialization.
% Our online planner achieves a latency of 120.0 ms per planning cycle, corresponding to 8.33 Hz.
Our online planner operates at 8.33 Hz with a latency of 120.0 ms.

%-------------------------------------------------------------------------

% \begin{table}[t]
% \centering
% \caption{Quantitative comparison on ClutteredEnv and InternScenes. The best performance is in bold, and the second-best is underlined.}
% \label{tab:environment_benchmark}
% \begin{tabular}{cccc}
% \toprule
% \textbf{Environment} & \textbf{Method} & \textbf{SR (\%)} & \textbf{SPL (\%)} \\
% \midrule
% \multirow{5}{*}{ClutteredEnv} 
%  & iPlanner~\cite{Yang-RSS-23}     & 85.6 & 83.9 \\
%  & ViPlanner~\cite{roth2024viplanner}    & 66.4 & 66.0 \\
%  & NavDP~\cite{cai2026navdp}        & 87.6 & \underline{84.5} \\
%  & SanD-Planner~\cite{wang2026sand} & \underline{87.8} & 82.1 \\
%  & Ours         & \textbf{90.1}    & \textbf{86.4}    \\
% \midrule
% \multirow{5}{*}{InternScenes}
%  & iPlanner~\cite{Yang-RSS-23}     & 46.8 & 44.4 \\
%  & ViPlanner~\cite{roth2024viplanner}    & 57.3 & 54.3 \\
%  & NavDP~\cite{cai2026navdp}        & 65.4 & 59.6 \\
%  & SanD-Planner~\cite{wang2026sand} & \underline{69.4} & \underline{59.9} \\
%  & Ours         & \textbf{71.8} & \textbf{62.5}   \\
% \bottomrule
% \end{tabular}
% \end{table}

\begin{table}[t]
\centering
\caption{Quantitative comparison on ClutteredEnv and InternScenes.}
\label{tab:quantitative}
\renewcommand{\arraystretch}{0.95}
\resizebox{\columnwidth}{!}{%
\begin{tabular}{lcccccccc}
\toprule
& \multicolumn{4}{c}{ClutteredEnv}
& \multicolumn{4}{c}{InternScenes} \\
\cmidrule(lr){2-5}\cmidrule(lr){6-9}
& \multicolumn{2}{c}{Easy}
& \multicolumn{2}{c}{Hard}
& \multicolumn{2}{c}{Home}
& \multicolumn{2}{c}{Commercial} \\
\cmidrule(lr){2-3}\cmidrule(lr){4-5}
\cmidrule(lr){6-7}\cmidrule(lr){8-9}
Method
& SR & SPL & SR & SPL
& SR & SPL & SR & SPL\\
\midrule
iPlanner~\cite{Yang-RSS-23}     & 89.8 & \underline{88.3} & 81.4 & 79.6 & 43.4 & 40.9 & 50.2 & 47.9 \\
ViPlanner~\cite{roth2024viplanner}    & 76.2 & 75.8 & 56.6 & 56.2 & 50.0 & 47.1 & 64.6 & 61.5 \\
NavDP~\cite{cai2026navdp}        & 90.8 & 87.9 & \underline{84.4} & \underline{81.1} & \underline{63.0} & \underline{56.6} & 67.8 & 62.6 \\
SanD-Planner~\cite{wang2026sand} & \underline{91.4} & 86.2 & 84.2 & 77.9 & 62.6 & 53.6 & \underline{76.2} & \underline{66.3} \\
Ours         & \textbf{93.4} & \textbf{90.2} & \textbf{89.0} & \textbf{84.6} & \textbf{69.8} & \textbf{59.8} & \textbf{76.4} & \textbf{67.4} \\
\bottomrule
\end{tabular}%
}
\end{table}

\subsection{Benchmark and evaluation metrics}
% We evaluate our method through online navigation experiments on the InternVLA-N1 System-1 benchmark~\cite{cai2026navdp} using Isaac Sim.

We evaluate our method on the InternVLA-N1 System-1 benchmark~\cite{cai2026navdp} through online navigation in Isaac Sim.
The benchmark includes two environments: ClutteredEnv, consisting of Easy and Hard categories, and InternScenes, consisting of Home and Commercial categories.
% A total of 2,000 episodes are sampled, with 500 episodes per category.
We select 10 scenes per category and sample 50 episodes per scene, yielding a total of 2,000 evaluation episodes.
% We report Success Rate (SR), which measures the proportion of successfully completed episodes, and Success weighted by Path Length (SPL), which measures path efficiency.
We report Success Rate (SR), which measures the proportion of successfully completed episodes, and Success weighted by Path Length (SPL), which measures path efficiency relative to the straight-line distance between the start and goal positions.
% Both metrics are averaged over the two categories within each environment.

%-------------------------------------------------------------------------

\subsection{Experimental results}

%-------------------------------------------------------------------------
% \subsection{Quantitative results}
We compare our method with existing learning-based local planners: iPlanner, ViPlanner, NavDP, and SanD-Planner.
% We compare our method with learning-based local planners.
% Table~\ref{tab:environment_benchmark} presents the quantitative results on ClutteredEnv and InternScenes.
All compared methods are evaluated on the same sampled episodes under identical simulation settings.
Table~\ref{tab:quantitative} presents the quantitative comparison on the ClutteredEnv and InternScenes benchmarks.
Diffusion-based planners generally outperform other learning-based methods, suggesting the benefit of modeling diverse navigation behaviors.
% In particular, our method achieves the best performance \textcolor{red}{in both environments, with 90.1\% SR and 86.4\% SPL on ClutteredEnv and 71.8\% SR and 62.5\% SPL on InternScenes.}
In particular, our method achieves the best SR and SPL across all categories, with substantial SR improvements of 4.6 and 6.8 percentage points over the second-best methods on Hard and Home, respectively.
The corresponding improvements in SPL indicate that our method improves navigation success without compromising path efficiency.
% Notably, our method improves SR over SanD-Planner by 2.3 and 2.4 percentage points on ClutteredEnv and InternScenes, respectively.
% These results demonstrate the robust navigation performance of our method across diverse environments.

%-------------------------------------------------------------------------
% \subsection{Qualitative results}

% In addition, we provide a qualitative comparison of navigation behaviors between our method and existing diffusion-based planners.
% We further compare our method qualitatively with existing diffusion-based planners.
We also qualitatively compare our method with existing diffusion-based planners.
As shown in Fig.~\ref{fig:qual}, DifiNav exhibits more stable navigation in challenging environments with narrow passages and complex obstacles.
% While existing methods often generate trajectories that approach obstacles too closely or pass through unsafe regions, our approach maintains sufficient clearance through collision-aware trajectory learning.
% Specifically, SanD-Planner often produces trajectories that become trapped in narrow spaces or attempt to pass beneath furniture, whereas our method follows safer routes.
% The advantage of our spatial representation is particularly evident when large obstacles severely occlude the current camera view.
The benefit of our spatial representation is particularly evident when large obstacles block the current camera view.
% In such situations, NavDP tends to generate trajectories intersecting these obstacles, whereas our method successfully navigates around them by leveraging historical observations to capture spatial information beyond the current field of view.
% While NavDP tends to generate paths through these obstacles, our method navigates around them by leveraging historical observations to capture spatial context beyond the current field of view.
% While NavDP struggles to find alternative paths around these obstacles, our method navigates around them by exploiting spatial context extended beyond the current field of view through historical observations.
While NavDP struggles to find alternative paths around these obstacles, our method successfully bypasses them by leveraging historical observations to capture spatial context beyond the current field of view.
% The importance of spatial understanding is further highlighted when the goal is located in a room separated by walls.
% Our method identifies a feasible route to the correct room by considering the surrounding spatial layout.
% In contrast, NavDP favors shorter paths without adequately considering room boundaries, often entering an incorrect room and attempting to navigate through walls toward the goal.
Similarly, when the goal lies in a separate room, DifiNav identifies a feasible route by considering the surrounding layout, whereas NavDP often enters an incorrect room and attempts to cross walls toward the goal.
% These results illustrate the ability of our framework to maintain spatial awareness and generate collision-aware trajectories, enabling reliable navigation in complex environments.
% These results highlight the ability of our approach to capture spatial context and support reliable navigation in complex environments.
These results highlight the benefits of modeling obstacle clearance in spatial representations and learning collision-aware trajectories for reliable navigation in complex environments.
%-------------------------------------------------------------------------

\begin{table}[t!]
\centering
% \caption{Ablation study of the proposed components on the Hard environment. Temporal denotes the use of four depth frames instead of a single frame, and Collision Reg. denotes collision-energy regularization.}
\caption{Ablation study of the proposed components on the Hard category. Col. denotes collision-energy regularization.}
\label{tab:components}
\begin{tabular}{ccccccc}
\toprule
Temporal & BEV & Col. & SR (\%) & SPL (\%) \\
\midrule
 &  &  & 82.4 & 78.2 \\
\checkmark  &     &  & 83.2 & 79.5 \\
\checkmark  &    \checkmark & & \underline{86.8} & \underline{81.4} \\
\checkmark  &    \checkmark & \checkmark  & \textbf{89.0} & \textbf{84.6} \\
\bottomrule
\end{tabular}
\end{table}

\begin{table}[t!]
\centering
\caption{Comparison of candidate trajectory safety on the Hard and Commercial categories.}
\label{tab:safety_metrics}
\begin{tabular}{llcccc}
\toprule
Category & Method & SCR (\%)  & MMC (m) \\
\midrule
\multirow{3}{*}{Hard} 
 & SanD-Planner       & 68.94 & 0.130 \\
 & Ours w/o Col. & 76.51  &   0.149 \\
 & Ours              & 78.82 & 0.162\\
\midrule
\multirow{3}{*}{Commercial} 
 & SanD-Planner       & 51.95  & -0.015 \\
 & Ours w/o Col. & 60.68 & 0.029  \\
 & Ours              & 62.22 & 0.029 \\
\bottomrule
\end{tabular}
\end{table}

%-------------------------------------------------------------------------
\subsection{Ablation studies}

We conduct an ablation study on the Hard category to assess the contribution of each component.
% As shown in Table~\ref{tab:components}, we progressively incorporate the components to examine their effects on navigation performance.
% We first consider a simple diffusion planner conditioned on a single depth image.
As shown in Table~\ref{tab:components}, a simple diffusion planner conditioned on a single depth image and a goal serves as the baseline.
% Extending the input to four consecutive frames provides temporal context and improves navigation performance.
Using four consecutive frames improves navigation performance by providing temporal context.
% We then introduce a distance-field-enhanced BEV representation that combines implicit BEV projection with predicted obstacle distances and their gradients.
% Compared with using temporal observations alone, this improves SR and SPL by 3.6 and 1.9 percentage points, respectively, highlighting the effectiveness of spatially structured representations with explicit obstacle clearance information for diffusion conditioning.
% Adding the distance-field-enhanced BEV representation further improves SR and SPL by 3.6 and 1.9 percentage points, respectively, indicating the value of spatial conditioning with explicit obstacle clearance information.
Adding the distance-field-enhanced BEV representation leads to further improvements in SR and SPL, indicating the value of spatial conditioning with obstacle clearance information.
% Finally, incorporating collision-energy regularization achieves the best performance, with 89.0\% SR and 84.6\% SPL.
Finally, collision-energy regularization yields the best performance, achieving 89.0\% SR and 84.6\% SPL.
% These results demonstrate the complementary benefits of distance-field-enhanced spatial conditioning and collision-energy regularization for local trajectory planning.
% These results demonstrate that both distance-field-enhanced spatial conditioning and collision-energy regularization contribute to improved local trajectory planning performance.
These results demonstrate the effectiveness of each component in improving local trajectory planning.

%--------------------------------------------

\begin{figure}[t!]
\centering{\includegraphics[width=\linewidth]{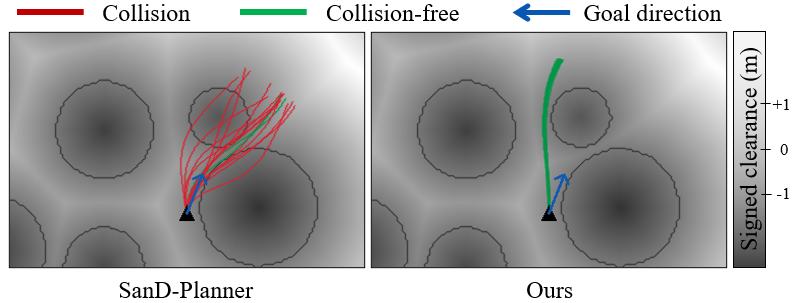}}
   \caption{Qualitative comparison of candidate trajectory safety.}
    \label{fig:clear}
\end{figure}

% To evaluate the safety of generated trajectories, we compare the candidates produced by SanD-Planner and our method before critic-based selection.
Moreover, we evaluate the safety of generated trajectories before critic-based selection.
% All methods generate $K=16$ candidates using 10 denoising steps without warm-start initialization, and each candidate is evaluated over the first 3 m of its arc length using a local 3D ESDF $E_t^{\mathrm{3D}}$.
% % The evaluation includes five scenes with five episodes per scene in each of the Hard and Commercial environments.
% % For this evaluation, we select five scenes with five episodes per scene in each of the Hard and Commercial environments.
% For this evaluation, we sample 50 episodes from each of the Hard and Commercial categories.
For this evaluation, we use 50 fixed episodes from each of Hard and Commercial.
To isolate candidate generation from closed-loop navigation behavior, all methods receive identical depth histories, relative poses, and goals.
Given each input, $K=16$ candidates are generated using 10 denoising steps without warm-start initialization.
% For each input, all methods generate $K=16$ candidates using 10 denoising steps without warm-start initialization.
% We use two metrics to assess candidate trajectory safety: Safe Candidate Ratio (SCR) and Mean Minimum Clearance (MMC).
We define two metrics: Safe Candidate Ratio (SCR) and Mean Minimum Clearance (MMC).
% Let $\mathcal{P}_{e,t}^{(k)}$ denote the set of points sampled along candidate trajectory $\tau_{e,t}^{(k)}$ at planning step $t$ in episode $e$.
Let $\tau_{e,t}^{(k)}(s)$ denote the position along candidate $k$ at planning step $t$ in episode $e$.
The minimum clearance and safety indicator are defined as
% \begin{equation}
% d_{e,t}^{(k)}
% =
% \min_{\mathbf{p}\in\mathcal{P}_{e,t}^{(k)}}
% E_{e,t}^{\mathrm{3D}}(\mathbf{p}),
% \quad
% a_{e,t}^{(k)}
% =
% \mathbbm{1}[d_{e,t}^{(k)}\geq 0],
% \end{equation}
\begin{equation}
d_{e,t}^{(k)}
=
\min_{s\in\mathcal{S}_{e,t}^{(k)}}
E_{e,t}^{\mathrm{3D}}(\tau_{e,t}^{(k)}(s)),
\quad
a_{e,t}^{(k)}
=
\mathbbm{1}[d_{e,t}^{(k)}\geq 0],
\end{equation}
% where $\mathbbm{1}$ is the indicator function.
where $\mathcal{S}_{e,t}^{(k)}$ is the set of sampled arc-length values and $\mathbbm{1}$ is the indicator function.
SCR measures the percentage of collision-free candidates, while MMC measures the average minimum clearance across all candidates.
Both are averaged across candidates, planning steps, and episodes.

% As shown in Table~\ref{tab:safety_metrics}, our method achieves the highest SCR in both environments, outperforming SanD-Planner by 9.88 and 10.27 percentage points on Hard and Commercial, respectively.
% These improvements demonstrate that our method generates a higher proportion of safe trajectories.
As shown in Table~\ref{tab:safety_metrics}, our method achieves the highest SCR in both categories, indicating its ability to generate collision-free trajectories more consistently.
Compared with the variant without collision-energy regularization, our full model shows further improvements in SCR, demonstrating the additional benefit of collision-energy regularization.
DifiNav also achieves safer clearance margins than SanD-Planner in both categories, suggesting a reduced risk of obstacle contact.
% Notably, a negative MMC indicates that the average minimum clearance falls inside obstacle boundaries.
It is worth noting that a negative MMC value indicates that the generated trajectories pass through obstacles on average.
% Fig.~\ref{fig:clear} further compares the safety of candidate trajectories generated by SanD-Planner and our full model.
Fig.~\ref{fig:clear} provides a qualitative comparison of generated candidates.
% While some candidates from SanD-Planner cross obstacle boundaries, our method generates a greater proportion of safe trajectories within free space, particularly around turns and nearby obstacles.
% While SanD-Planner produces trajectories that cross obstacle boundaries, our method generates more collision-free paths, particularly near turns and obstacles.
While SanD-Planner often produces obstacle-intersecting trajectories, our method generates more collision-free trajectories, particularly when navigating around corners or passing through narrow passages.
% These results demonstrate that distance-field-based spatial conditioning and collision-energy regularization improve the safety of generated trajectories.

%-------------------------------------------------------------------------
% \subsection{Real-world experiments}

%-------------------------------------------------------------------------

\section{Conclusion} 
In this paper, we propose DifiNav, a diffusion-based local navigation framework that incorporates distance-field information into spatial representation learning and trajectory generation.
To this end, our method constructs a robot-centric BEV representation from historical depth observations and enhances it with distance-field cues.
% We also introduce differentiable collision-energy regularization to encourage safer trajectory generation.
We also introduce differentiable collision-energy regularization to directly account for obstacle clearance during training.
% Experiments on the InternVLA-N1 System-1 simulation benchmark show that DifiNav achieves the highest navigation performance across diverse environments.
Experiments on the InternVLA-N1 System-1 simulation benchmark demonstrate superior navigation performance across diverse environments.
% % In particular, our method generates more reliable trajectories in challenging scenarios by leveraging spatial context beyond the current camera view, while maintaining greater clearance from surrounding obstacles.
% % These results highlight the effectiveness of combining spatially informed representations with collision-aware learning for reliable local navigation.
% By leveraging spatial context beyond the current camera view, our method generates more reliable trajectories with greater obstacle clearance in challenging scenarios.
% In particular, our method captures the surrounding spatial structure and generates safer trajectories with improved obstacle clearance in challenging scenarios.
In particular, our method generates safer and more stable trajectories when maneuvering around complex obstacles and passing through narrow passages.
These results highlight the effectiveness of combining spatial representations with collision-aware learning for reliable local navigation.
% These results highlight the effectiveness of combining spatial representations with collision-aware learning for reliable local navigation.

% \section*{Acknowledgments}

%% Use plainnat to work nicely with natbib. 

% \bibliographystyle{plainnat}
\bibliographystyle{IEEEtran}
\bibliography{references}

\end{document}